\documentclass[letterpaper,twocolumn,10pt]{article}
\usepackage{usenix2019_v3}
\usepackage[T1]{fontenc}
\usepackage{iftex}
\ifPDFTeX
    \usepackage[utf8]{inputenc}
\fi
\usepackage{times}
\usepackage{microtype}
\usepackage{graphicx}
\usepackage{booktabs}
\usepackage{multirow}
\usepackage{array}
\usepackage{amsmath,amssymb,amsthm}
\usepackage{algorithm}
\usepackage[noend]{algpseudocode}
\usepackage{enumitem}
\usepackage{xspace}
\usepackage{url}
\hypersetup{hidelinks}
\usepackage{pdfpages}
\usepackage[numbers,sort&compress]{natbib}
\setlist{itemsep=4pt, parsep=0pt, topsep=3pt, partopsep=0pt}
\setlist[itemize]{leftmargin=1em}
\setlist[enumerate]{leftmargin=1.2em}
\newcommand{\nummcp}{26}
\newcommand{\numtools}{713}
\newcommand{\numreadtools}{398}
\newcommand{\numwritetools}{315}
\newcommand{\pcwritetools}{44}
\newcommand{\sys}{\textsc{ToolVisor}\xspace}
\newcommand{\app}{Copilot Tuning\xspace}

\newcommand{\sdk}{\sys{} SDK\xspace}

\newcommand{\tool}[1]{\texttt{#1}}
\newcommand{\para}[1]{\smallskip\noindent{\bf #1}}
\newcommand{\upara}[1]{\smallskip\noindent\underline{\bf #1}}
\newcommand{\tpara}[1]{\smallskip\noindent$\blacktriangleright$ {\bf #1}}

\newcommand{\supp}[1]{Supplement~\S#1}
\newcommand{\Supp}[1]{Supplement~\S#1}
\newcommand{\suppref}[1]{Supplement~\S#1}
\newif\ifshoweditorialtodos
\showeditorialtodosfalse

\newcolumntype{L}[1]{>{\raggedright\arraybackslash}p{#1}}

\newtheorem{proposition}{Proposition}

\usepackage{xcolor}
\newif\ifshowtodos
\showtodostrue   

\newif\ifshowreview
\showreviewtrue   
\newcounter{cmtctr}

\newcommand{\numlimited}{25}
\newcommand{\numexact}{688}
\newcommand{\pclimited}{3.5}
\newcommand{\pcexact}{96.5}
\newcommand{\numsearchlimited}{16}
\newcommand{\handlermedian}{598}

\title{\vspace{-0.5em}\sys: Interface Virtualization for
Speculative Tool Execution by AI Agents\\
\vspace{-0.2em}}

\author{
\parbox{\textwidth}{\centering
{\rm Suman Nath, Shilpa Prabandham, Leonardo de Oliveira Nunes, Ranveer Chandra,\\
Gabriel Batista de Almeida, Anita Rajan, Prakul Gupta, Aditi Jain, Loc Huynh,\\
Angels de Luis Balaguer, Khushboo Aggarwal, Alina Zaieva, Tusher Chakraborty}\\
{\rm \texttt suman.nath@microsoft.com}
\\[0.4em]
Microsoft}
} 

\date{}

\begin{document}
\maketitle

\begin{abstract}
AI agents increasingly call tools that modify external services. Training, evaluation, and planning often need to execute such calls \emph{speculatively}: observing their consequences without exposing their side effects. Because live writes can be irreversible, current practice replaces real tools with mocks, which lack live state and drift from real service behavior.

We present \sys, which makes live write tools safe for speculative execution by virtualizing tool interfaces rather than the underlying services. Without releasing writes or replicating service state, \sys keeps each write's effects in a session-private log and merges them into live read responses, so dependent calls observe speculative changes. A shared runtime provides stable identities for objects that do not yet exist and controlled release of deferred writes; service-specific handlers define how each write changes later reads. We also characterize when speculative reads can be reconstructed exactly and what handlers do otherwise.

\sys is deployed in Microsoft's \app, where it virtualizes \numtools{} tools across \nummcp{} tool servers and, in one tenant, served 12.28 million tool calls in November 2026. Tuning with virtualized tools instead of mocks raises task pass rates from 66.7\% to 83.3\% for model tuning and from 38.2\% to 48.0\% for skill tuning. In inference-time search, virtualization lets tree search explore alternative writes before committing, raising pass@1 on 600 AutomationBench tasks from 48.6\% to 77.0\%. In production tuning, virtualization also cuts per-trajectory tool latency by 11\% across 548 trajectories. Handlers need a median of \handlermedian{} lines per tool server, and inspection finds that exact reconstruction is possible for \pcexact\% of tools; the rest, mostly search tools, depend on service semantics that their interfaces do not expose.
\end{abstract}

\section{Introduction}
\label{sec:intro}

Through interfaces such as the Model Context Protocol (MCP)~\cite{mcp-spec}, AI agents increasingly call tools that send email, manage calendars, create documents, and modify business records, often in dependent workflows that read and modify state across services~\cite{webarena,toolsandbox,taubench,agentbench}.

Many agent workloads require \emph{speculative tool execution}: running tool calls and observing their consequences without exposing their effects. Reinforcement-learning post-training~\cite{deepseekmath,deepseekr1,retool} explores alternative actions over many \emph{rollouts} (runs of the agent on a task) and computes rewards without modifying shared state. Evaluation harnesses run workflows without leaving effects behind. Inference-time search, such as Monte Carlo Tree Search (MCTS)~\cite{mcts-survey,tooltree}, explores candidate trajectories before committing to one. All three arise in Microsoft's \app~\cite{copilot-tuning}, which helps customers tune agents on their own workflows, data, and tools, from Outlook and Teams to their own MCP servers.

Consider an agent that creates a draft email, updates it, retrieves it to verify the change, and sends it. None of these calls may modify the real mailbox, yet \emph{create} must return an identifier that later calls can use, \emph{update} must change the speculative draft, and \emph{get} must return an updated draft that does not exist in the service. Buffering writes or returning synthetic successes cannot provide these semantics: later reads must reflect both live state and tentative changes.

Because writes such as sending email are irreversible, speculative workloads today use live tools only for read-only workflows and mocks for everything else~\cite{wiremock,opaque-service-virtualization}. A mock must reproduce everything the agent can observe: the service's data and the behavior of every read, including errors, pagination, and consistency. Keeping it faithful is hard because services change: in one 27-day window, 45.1\% of 10,929 public MCP servers changed their tool definitions~\cite{histor2026}, and commercial ML APIs shifted behavior in more than 60\% of 63 API--dataset pairs over two years~\cite{chen2022hapi}. Pairing live reads with mocked writes fails as well: a draft created by a mocked write never appears in the next live read. Sandboxes and test tenants~\cite{test-tenant} run real services in isolation, but they need control of the service's environment or a separate deployment kept aligned with production in data, users, permissions, and policies. With synthetic data, they also lack the customer's documents and conventions, and parallel rollouts still modify their shared state. Whenever a workflow writes, agents are thus trained and evaluated against an approximation of the service (\S\ref{sec:related-work}).


Our key insight is that it suffices to virtualize the \emph{interfaces} through which agents observe and modify services, not the services themselves. Conceptually, each speculative session is a copy-on-write overlay on the live service. Unlike a file-system or VM overlay, the base cannot be snapshotted, forked, or rolled back; identifiers are assigned by the service; and reads are paginated, ranked, and computed by logic the agent cannot see. In \sys, a proxy between the agent and its tools keeps a private \emph{session} for each speculative trajectory and passes each call to a \emph{handler}: service-specific code that models how the service's writes change later reads. A write never reaches the service; the handler returns a result in the tool's normal format, such as a speculative identifier, and records the write's modeled effects in the session. A read still goes to the live service, and the handler merges the session's effects into the response, or builds the response from those effects alone when the object exists only in the session. When the trajectory ends, the session is discarded, as in tuning, or committed after approval, as in MCTS, by replaying its writes with real identifiers substituted for speculative ones. Because the live service remains authoritative for everything the session has not changed, handlers need no change as data evolves. Realizing this overlay raises four systems questions.

\para{What should a later call observe?} A created draft must appear in get and list calls, an update must keep omitted fields, and a deletion may shift counts and page boundaries. These tool-specific relationships cannot be inferred from schemas.

\para{How do speculative objects keep their identity?} Create returns an identifier $v$ for an object absent from the service, which later update, get, and send calls use. On commit, $v$ must be replaced by the real identifier in reference fields, but not where the same string appears in an email subject or body.

\para{How can deferred writes be released safely?} Committing the draft means creating it, obtaining its identifier, updating it, and sending it, each depending on the last. If the create times out, the draft may or may not exist: retrying may duplicate it; proceeding leaves later calls without an identifier.

\para{When is a correct virtualized answer possible?} Interfaces may not expose enough state. Deleting the first item of a full page may require an unseen replacement from the next page, and ranked search may depend on hidden ordering logic, so a plausible answer can be wrong.

We designed and implemented \sys to answer these questions. A shared runtime manages session history, effect ordering, persistence, and commit; service-specific handlers encode how speculative effects change later observations (\S\ref{sec:design}). At commit, \sys substitutes real identifiers only in declared reference fields, records each outcome before dispatching the next write, and stops on an uncertain outcome unless retry is safe. It does not roll back writes that have already been applied when a later write fails. We give a necessary and sufficient condition under which interface observations determine the correct speculative result, and sufficient conditions under which effect-based reconciliation is correct. Guided by these results, handlers issue bounded supporting reads and otherwise return a declared approximation or reject the call (\S\ref{sec:information}).


\para{Deployment and the \sdk.} \sys has run in production in Microsoft \app since February 2026, virtualizing \numtools{} tools (\pcwritetools\% write) across \nummcp{} tool servers. In November 2026, one tenant alone issued 12.28 million virtualized tool calls from 2.06 million sessions; 25.8\% of sessions contained at least one write. We will open-source the shared runtime as the \sdk so third-party tool owners can virtualize their own tools.

\para{Evaluation.} Our evaluation of the production system shows that virtualized tools make tuning more effective than mocks: in task pass rate, model tuning gains 25.0 points (versus 8.3 with mocks) and skill tuning 12.2 (versus 2.4). They also make inference-time search effective: on 600 AutomationBench tasks, tree search reaches 77.0\% pass@1 with virtualization but only 48.6\% when it must commit at each write, barely above single-shot inference (43.7\%). Merged reads are slower than real calls, but writes and reads served from the session are much faster, so per-trajectory Office-tool latency falls by 11\% across 548 production trajectories. Finally, handlers need a median of \handlermedian{} lines per tool server, and inspection finds exact reconstruction is possible for \pcexact\% of tools; the rest depend on service semantics that their interfaces do not expose.

This paper makes four contributions:
\begin{itemize}
\item \emph{Interface-level tool virtualization}, which makes live write tools safe for speculative execution.
\item Mechanisms for read reconciliation, stable speculative identities, and controlled release, implemented in a shared runtime separate from service-specific handlers.
\item Conditions under which speculative reads can be reconstructed exactly.
\item A production deployment in \app, its evaluation and lessons learned.  
\end{itemize}

\section{Background and Goals}
\label{sec:contract}

\subsection{\app}
\label{sec:background-app}

\app~\cite{copilot-tuning} lets an organization adapt Microsoft Copilot to its terminology, style, and business processes by tuning private, tenant-specific agents on its own data. The organization defines \emph{tasks}, workflows it wants an agent to perform, such as preparing a leadership briefing or coordinating employee onboarding. Each task has example prompts and a \emph{rubric}: criteria against which the agent's output and actions are scored. Its features include (1) \emph{model tuning} that updates a model's weights, e.g., by reinforcement learning with rubric scores as rewards; (2) \emph{skill tuning} that refines the agent's natural-language instructions, or \emph{skill}; and (3) \emph{inference-time search} that uses MCTS~\cite{mcts-survey} to explore candidate trajectories for a request before acting on one.

Tuning and search both run many rollouts of the agent and its tool calls on task prompts and score the resulting trajectories against the rubric: tuning learns from the scores, and search uses them to select a trajectory. Ideally, rollouts call the tools the deployed agent will use, against the organization's real services, yet they must not change the organization's data: tuning rollouts never take effect, and most search rollouts explore actions that will not be taken. \sys lets rollouts call live write tools {\em safely} by running each in its own speculative session. Tuning discards the session once the rollout is scored, so no write reaches a service; search commits only the selected trajectory, after the user approves it.

\subsection{Problem Setting}

We consider an agent invoking tools that accept structured arguments and return structured responses. A call is a \emph{write} if it can change state observed by users, services, or later calls, as when it sends a message, modifies a meeting, edits a shared document, or triggers a downstream workflow; such effects may be irreversible or only partly compensable. All other calls are \emph{reads}. A \emph{write tool} is one whose calls can be writes.

A \emph{speculative session} executes a sequence of dependent tool calls without releasing their writes: within the session, later calls observe earlier writes as if they had taken effect; outside it, nothing changes unless the session is committed (where supported and enabled), releasing its writes to the real services. The central question is thus: \emph{how can an agent call live write tools speculatively, observing the consequences of tentative writes through later calls, while controlling whether those writes ever become externally visible?}

\subsection{Goals}
We seek five properties, assuming that every call passes through the proxy, is correctly classified as a read or write, and is supported by its handler, and that handlers are trusted code that does not bypass the proxy. Table~\ref{tab:rw-desirable} compares prior approaches on the four properties that distinguish them.

\tpara{Realism.} Speculative execution should observe the live service's actual data and behavior, not a replica or model.

\tpara{Safety.} Speculative writes must not reach live services before explicit commit. Commit must respect dependencies and record progress, including uncertain outcomes.

\tpara{Composability.} Dependent calls must observe earlier speculative effects (e.g., creates appear in later reads, and updates preserve earlier changes), and objects created in the session keep stable identifiers that later calls can use.

\tpara{Isolation.} Parallel rollouts for one user must not observe or interfere with one another's uncommitted changes.

\tpara{Compatibility.} Virtualized tools should be drop-in replacements, with the real tools' arguments and response schemas, and work across heterogeneous services without modifying them; developers supply only service-specific semantics.

\subsection{Non-Goals and Limitations}
\label{sec:nongoals}

\sys virtualizes behavior visible through tool interfaces, not the whole external environment, and not every call can be virtualized exactly (\S\ref{sec:information}). Its non-goals are:

\tpara{Full service emulation or snapshot isolation.} \sys does not reproduce hidden service computation, downstream workflows, the actions of external actors, or values known only after real execution. Because reads observe live services, it provides no snapshot isolation, repeatable reads, or serializability under concurrent external changes.

\tpara{Atomic or guaranteed commit.} Commit runs against independent services and may fail or have uncertain outcomes. If a later write fails, the successful prefix remains visible, and discarding the session cannot undo it; provider idempotency, outcome lookup, or compensation can strengthen recovery.

\tpara{Universal virtualization.} \sys covers only calls that pass through its proxy and whose client-visible effects can be modeled. Side-effecting reads (e.g., a read that marks a message as read), secondary transports, and out-of-band actions must be routed through \sys; calls that depend on opaque service behavior need special support, a weaker contract, or refusal.

\begin{table*}[ht]
\centering
\footnotesize
\begin{tabular}{lccccc}
\toprule
\textbf{Approach} &
\shortstack{\textbf{Live}\\\textbf{state}\\\textit{(realism)}} &
\shortstack{\textbf{Effect}\\\textbf{isolation}\\\textit{(safety)}} &
\shortstack{\textbf{Dependent}\\\textbf{calls}\\\textit{(composability)}} &
\shortstack{\textbf{Unmodified}\\\textbf{services}\\\textit{(compatibility)}} &
\shortstack{\textbf{Heterogeneous}\\\textbf{tools}\\\textit{(compatibility)}} \\
\midrule
Direct execution & \checkmark & $\times$ & \checkmark & \checkmark & \checkmark \\
Mocks / service virtualization~\cite{opaque-service-virtualization,wiremock} & $\times$ & \checkmark & $\sim$ & \checkmark & $\sim$ \\
LLM-emulated tools~\cite{toolemu,stabletoolbench} & $\times$ & \checkmark & $\sim$ & \checkmark & \checkmark \\
Test tenants~\cite{test-tenant} & $\sim$ & \checkmark & \checkmark & \checkmark & $\sim$ \\
Human-in-the-loop approval & \checkmark & $\sim$ & $\sim$ & \checkmark & \checkmark \\
Sandboxing / replication~\cite{firecracker,determinator,remus} & $\sim$ & \checkmark & \checkmark & $\times$ & $\times$ \\
Saga-style compensation~\cite{sagas} & \checkmark & $\times$ & \checkmark & \checkmark & \checkmark \\
Classical speculative execution~\cite{speculator,dse} & $\sim$ & \checkmark & \checkmark & $\times$ & $\times$ \\
\sys (this paper) & \checkmark & \checkmark & \checkmark & \checkmark & \checkmark \\
\bottomrule
\end{tabular}
\vspace{-0.05in}
\caption{Approaches to speculative tool execution (\checkmark{} supported, $\times$ unsupported, $\sim$ partial or deployment-dependent). \emph{Live state}: reads reflect the deployed service; \emph{effect isolation}: effects stay private until commit; \emph{dependent calls}: later calls see earlier effects.}
\label{tab:rw-desirable}
\vspace{-0.1in}
\end{table*}

\section{Related Work}
\label{sec:related-work}

Table~\ref{tab:rw-desirable} compares prior approaches against the goals in \S\ref{sec:contract}.

\para{Tool-using agents and approval.} Tool use is now a core capability of language-model agents~\cite{react,toolformer,apibank,gorilla,restgpt}. Prior work optimizes multi-step tool-use trajectories~\cite{retool,agentflow}, searches over candidate actions~\cite{treesearchagents,tooltree}, and benchmarks long-horizon interaction~\cite{alfworld,webshop,voyager,mind2web,browsergym,osworld,toolsandbox,taubench,agentbench}. Deployed agents commonly call write tools safely by asking a user to approve each side-effecting action. This works when a person is in the loop, but not for automated exploration: training, evaluation, and search issue far more tentative writes than anyone can review. GoEx~\cite{goex} instead lets agent actions execute and relies on undo and damage confinement afterward. \sys keeps writes private until commit, so exploration needs neither per-action approval nor undo.

\para{Mocks, emulators, and test environments.} Mocks and service-virtualization systems replace services with synthetic models or recorded interactions~\cite{opaque-service-virtualization,wiremock}. LLM-based emulators avoid hand-written models: ToolEmu emulates tools from their specifications and inputs~\cite{toolemu}, and StableToolBench combines cached API responses with LLM simulators~\cite{stabletoolbench}. Simulated environments such as AppWorld~\cite{appworld} implement apps and synthetic users from scratch, giving controllable, resettable state at the cost of reimplementing each service. In all these cases, simulated state may diverge from live state, and dependent operations need consistent identities, state transitions, and query semantics that neither recordings nor language models guarantee. Nor would generating a mock from a \sys handler close this gap. A handler encodes only how writes change later reads; a mock must also reproduce data, pagination, errors, and consistency, which \sys takes from the live service and where the mocks in our tuning studies diverged (\S\ref{sec:eval-benefits}). Test tenants~\cite{test-tenant} run real services on separate, often synthetic, data; they protect production but carry the alignment, data, and shared-state costs of \S\ref{sec:intro} and need a reset between rollouts. \sys is orthogonal to the data behind the service and can equally give each rollout private state over a synthetic tenant.

\para{Isolation, overlays, and speculative execution.} Sandboxes, lightweight VMs, private workspaces, and speculative execution systems isolate or withhold effects~\cite{sfi,drawbridge,firecracker,determinator,remus,speculator}, but require control of the execution, storage, or communication substrate, which independently operated services do not offer. Some services offer a native dry-run mode, such as Kubernetes server-side dry-run~\cite{k8s-dryrun}, which validates a request without persisting it; later calls, however, cannot observe its effects. The closest analogue is a copy-on-write overlay: union file systems merge a read-only lower layer with a private writable upper layer~\cite{unionfs}. \sys applies this idea at the tool interface, where no uniform namespace exists, so how a private effect changes a read depends on each service's resources, identities, and query semantics. 
Sagas~\cite{sagas} compensate real operations after failure; \sys withholds writes until commit.

\para{Transactional state and durable workflows.} Multiversion concurrency control, write-ahead logging, nested transactions~\cite{reed-mvcc,bernstein-goodman,aries,moss,gray-reuter}, and durable workflow runtimes~\cite{beldi,netherite} inform \sys's session-private views and durable operation records, but they assume control over storage and concurrency. Bayou~\cite{bayou} lets reads observe tentative writes before they commit, and session guarantees~\cite{session-guarantees} define read-your-writes for a client's session; \sys provides a similar guarantee over services it neither replicates nor controls. Agents span services with unrelated APIs and no shared transaction boundary.

\vspace{-0.1in}
\section{\sys Design}
\label{sec:design}

\begin{figure}[t]
\centering
\includegraphics[width=0.92\columnwidth]{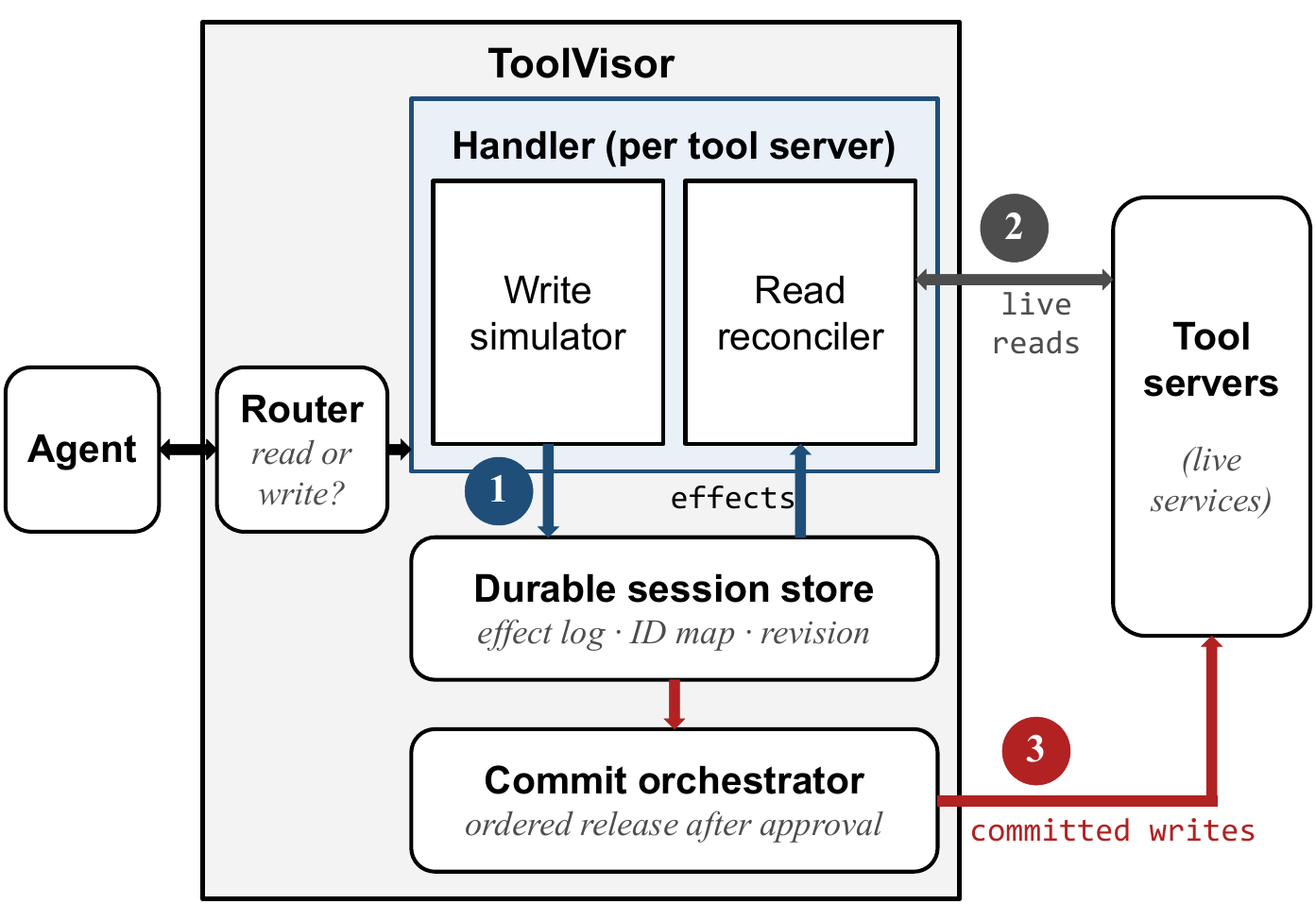}
\vspace{-0.1in}\caption{Architecture of \sys. (1)~The handler simulates a write without sending it to the service, records its effects in the session store, and returns a response, e.g., with speculative identifier~$v_1$. (2)~A read goes to the live service, and the handler merges in the session's effects.
(3)~After approval, the commit orchestrator replays the writes in order over a separate write path and maps $v_1$ to its real identifier.}
\vspace{-0.1in}
\label{fig:architecture}
\end{figure}

\sys sits between an agent and independently operated tool servers, exposing the original tools unchanged (Figure~\ref{fig:architecture}). It keeps a private \emph{session} for each speculative trajectory. A \textbf{write} never reaches the service: \sys simulates it, records its effects in the session, and returns a response the real tool could have returned. A \textbf{read} goes to the live service, and \sys adjusts the response to reflect the session's earlier writes. A session is eventually \textbf{discarded} (e.g., in tuning) or \textbf{committed} (e.g., in MCTS); commit replays its writes against the real services in order.

Conceptually, a session is a private overlay on live service state, like a union file system's writable upper layer (\S\ref{sec:related-work}), except that how the overlay changes a read must be defined per service. The service remains authoritative for everything the agent has not changed. This separates what an action looks like to the agent from when it takes effect in the world.

\subsection{Components}
\label{sec:design-arch}

\sys has four components. A \emph{proxy} exposes each tool server's original interface, so neither agents nor services change. It routes each call, identified by its server-qualified tool name and authenticated session, to that server's handler. A \emph{handler} encodes one tool server's semantics: it classifies each call as a read, a write, or unsupported; simulates writes; adjusts later reads; and declares what commit depends on. A \emph{session store} keeps each session's ordered log of writes with their effects and responses, plus commit state: the speculative-to-real identifier mapping $M_s$, a revision number advanced by each recorded write, and commit progress. A \emph{commit orchestrator} replays approved sessions against the real services.

The proxy, session store, and commit orchestrator form a shared runtime that owns persistence, ordering, session isolation, and commit progress; handlers supply only service-specific semantics (\S\ref{sec:sdk}). A handler covers all related tools in a tool server: supporting \tool{CreateDraft} also requires modeling the get, list, search, update, and send calls that later observe the draft. Calls it cannot model safely are rejected.

We next cover writes (\S\ref{sec:design-writes}), reads (\S\ref{sec:design-reads}), and commit (\S\ref{sec:design-commit}), answering three of the introduction's questions; \S\ref{sec:information} answers the fourth: when a correct read is possible at all.

\subsection{Virtualized Writes}
\label{sec:design-writes}

For a write, the handler computes the write's \emph{effects} and a \emph{speculative response}; the service is never called.

\para{Effects.} An effect is a tool-visible state change, not a deferred call: a \emph{create} introduces an object, an \emph{update} modifies some of its fields, a \emph{delete} hides it, and a \emph{move} removes it from one scope and introduces it into another. Expressing writes as effects lets reads reconcile them without understanding each write tool; for example, a listing need not know \tool{UpdateDraft} to see that a draft's body changed. One write may produce several effects that change several later reads, yet it remains a single action at commit. A session $s$ records an ordered list of writes $W_s=[w_1,\ldots,w_n]$, each with its server-qualified tool name, arguments, speculative response, optional retry key, and effects $\Delta E_i$. The session's effect history is their concatenation, $E_s=\Delta E_1 \| \cdots \| \Delta E_n$. Reads consume $E_s$; commit replays $W_s$.

\para{Speculative responses.} The response follows the tool's schema and carries the values dependent calls need, such as identifiers and version fields: a speculative \tool{CreateDraft} returns a {\em speculative identifier} $v_1$ that later calls use as if it were real. Before acknowledging a write, \sys validates the request's shape, its resource scope, and the modeled response's invariants. Checks that depend on live state, such as permissions on a shared folder, are left to the service at commit: a speculative success means only that the session accepted the write, not that the real write will succeed.

\para{Durability and immutability.} \sys records the write, its response, and its effects before returning the response, so the agent never receives an identifier for an unsaved write, and a session survives a restart of the proxy. Acknowledged writes are immutable. Because nothing has reached the service, an uncommitted session can be discarded without compensation.

\para{Concurrent and repeated calls.} Parallel calls issued in one agent step are serialized optimistically: \sys records a write only if the session is unchanged since the write was simulated, and otherwise re-simulates it against the updated history. A retried call with the same retry key and an identical request returns the earlier response instead of recording a second write; a call without a key is always a new write. These rules keep the session history consistent; they do not make the service's own writes idempotent.

\subsection{Read Reconciliation}
\label{sec:design-reads}

Deferring a write is easy; reconstructing what later reads should observe is not. One write can affect many reads, each with its own response shape and scope: creating a draft changes a get by its identifier, a listing of the drafts folder, and a mailbox search. Rather than special-case each pair of write and read tools, \sys models effects over logical resources, such as messages and folders, and projects them into whichever reads they affect.

Each read passes through four steps: \sys obtains a \emph{base} response, normally from the live service; selects the session's effects \emph{relevant} to the read; \emph{folds} them into the response; and \emph{repairs} the result to satisfy the tool's contract.
For read tool $t$, arguments $a$, and session $s$, $t$'s handler computes
\[
\resizebox{\columnwidth}{!}{$\mathsf{View}(s,t,a)=\mathsf{Repair}\bigl(\mathsf{Fold}(\mathsf{BaseRead}(t,a),\mathsf{Relevant}(E_s,t,a))\bigr).$}
\]

Suppose an agent creates a draft, updates its body, and lists its drafts. $\mathsf{BaseRead}$ returns the live drafts folder, $\mathsf{Relevant}$ selects the create and the update, $\mathsf{Fold}$ inserts the draft and applies the update, and $\mathsf{Repair}$ places the draft in sort order and adjusts the reported count. The agent sees, and \app can grade, a draft that never exists in the service.

\upara{$\mathsf{BaseRead}$.} It normally invokes the live read with the caller's authorization; we call such a call to the real tool a \emph{native dispatch}. For an object that exists only in the session, such as draft $v_1$, the handler skips the native dispatch, and $\mathsf{Fold}$ builds the response from recorded effects alone.

\upara{$\mathsf{Relevant}$.} It selects the effects that may influence the response, erring toward safety: if the handler cannot establish the read's scope or tell whether a pending effect changes the result, it rejects the read rather than silently omitting the effect or exposing it too broadly.

\upara{$\mathsf{Fold}$.} It applies the selected effects in log order: {\em creates} introduce objects, {\em updates} modify them, {\em deletes} suppress them, and {\em moves} transfer them between scopes. Log order ensures that sequences such as create-then-update and move-then-update yield the state the agent's actions imply.

\upara{$\mathsf{Repair}$.} Folding can break the tool's contract: a count may no longer match the objects, an inserted object may fail the query's filter, or items may fall out of order. $\mathsf{Repair}$ restores these invariants; e.g., a listing filtered by subject includes the speculative draft only if its subject matches, and places it by the requested sort. For paginated reads, handlers declare per tool whether speculative objects may be injected into the current page, whether results are trimmed to the requested limit, and whether a reported count can be adjusted exactly.

\para{Read paths.} Whether a read can be reconstructed depends on its arguments, the pending effects, and the available observations, not merely on its tool name (\Supp{S3} tabulates the cases). A reconstructible read takes one of three paths, which we use throughout the evaluation. An \emph{effect-local} read is constructed entirely from recorded effects, without a native dispatch (e.g., a get of draft $v_1$). A \emph{baseline-preserving} read reconciles effects into a single native response (e.g., a patch to a known object). A \emph{read-amplified} read issues more native dispatches than the real call would, such as fetching the next page to refill a deletion.

\para{When exact reconstruction fails.} Some responses cannot be repaired from one native response, such as a full page after a deletion, whose correct contents include an item from the next page (\S\ref{sec:information-examples}). The handler then falls back in order. It first \textbf{reads more}, taking the read-amplified path, if additional permitted reads yield a complete, consistent view. Otherwise, it \textbf{approximates}, e.g., matching speculative drafts lexically against a search query instead of reproducing the service's relevance ranking; approximations use the normal response schema and are not marked as such. If no useful approximation exists, it \textbf{rejects} the read. Each handler chooses explicitly, per read, between approximating and rejecting (\S\ref{sec:information-beyond}).

\para{Errors and consistency.} Reconciliation changes only what the session's effects require, preserving unrelated response fields, protocol metadata, and service errors. A service failure remains a failure unless the handler defines a session-only case, such as getting a session-created draft. A malformed success response is never treated as an empty collection, which would hide live state. If the handler cannot decode a request or response, select the relevant effects, or repair the result, it rejects the call: it leaves the effect log unchanged and returns a virtualization error, which the agent sees as a failed tool call distinct from service errors. Reconciliation provides read-your-writes relative to each live response, not snapshot isolation (\S\ref{sec:nongoals}): two reads in a session may see an intervening external change, such as a new message.

\subsection{Dependencies, Commit, and Recovery}
\label{sec:design-commit}

Commit makes a speculative workflow real by executing $W_s$ in order; tuning never commits (\S\ref{sec:background-app}). Because services share no transaction boundary, \sys records progress durably and handles partial and uncertain failures explicitly.

\para{Approval and ordering.} Commit runs only after the user approves a specific revision of the session; because the agent may keep calling tools while approval is pending, the revision pins exactly what was approved.
\sys then validates the whole sequence and freezes that revision, so writes recorded afterward are not committed. A single worker owns each commit. For each write in order, \sys resolves its references, durably records its intent, dispatches it to the real tool, and durably records the outcome and any real identifiers before moving on. Successful writes therefore always form a durably known prefix of $W_s$.

\para{Dependency resolution.} A write $w_j$ \emph{depends} on an earlier write $w_i$ if a reference field that $w_j$'s handler declares holds a speculative identifier returned by $w_i$. Dependencies may cross services: the identifier $v_1$ from a calendar's \tool{CreateEvent} may appear in a later \tool{UpdateEvent} or a project tracker's \tool{CreateWorkItem}. During commit, \sys fills the mapping $M_s$. When the real \tool{CreateEvent} returns $r_1$, \sys durably records $v_1 \mapsto r_1$ with that write's outcome. Before dispatching each later write, it replaces every speculative identifier $v$ in the write's declared reference fields with $M_s(v)$, so commit never sends an unmapped speculative identifier to a service.
References embedded in opaque text or connector-specific encodings fall outside this mechanism and need handler-specific rewriting.

\para{Failures.} A dispatched write succeeds, fails, or has an unknown outcome. Success advances commit; a failure stops it, and counts as having no effect only if the service confirms nothing happened. A lost response or a crash after recording intent leaves the outcome unknown.
\sys retries only if the service offers idempotency or an authoritative outcome lookup; otherwise it marks the session \emph{indeterminate} and retains its state for reconciliation. E.g., a timed-out {\em create} without safe retry stops commit before the {\em update}, avoiding both a duplicate draft and an update without a real identifier.

For known outcomes, commit is \emph{prefix-exact}: if $w_k$ fails, exactly $w_1,\ldots,w_{k-1}$ have taken effect. The commit progress exposes this boundary, so the agent or \app can inspect, repair, skip, or retry the remaining writes; the runtime does none of these automatically. This is weaker than atomic commit but more useful than an opaque partial failure. These rules cover all five failure windows (\Supp{S2}), which fall into three cases. Before its intent is recorded, a write is unattempted. Once its outcome is recorded, commit continues or stops at a known prefix. In between, including when the service succeeded but \sys has not yet recorded it, the outcome is unknown and handled as above.

\subsection{Correctness Properties}
\label{sec:design-properties}

Under the assumptions of \S\ref{sec:contract}, \sys ensures:
\begin{enumerate}
\item \textbf{Pre-commit non-externalization.} No speculative write reaches a service before commit.
\item \textbf{Session non-interference.} A session's uncommitted effects never appear in another session's reads or commits.
\item \textbf{Modeled read-your-writes.} Reads apply all relevant earlier effects, in order, to a live or locally constructed response; otherwise, the handler approximates or rejects.
\item \textbf{Stable speculative identity.} Dependent calls see the same speculative identifier, which commit replaces only in declared fields and only after durably recording the real one.
\item \textbf{Controlled ordered commit.} Commit executes the approved revision in order, durably recording each write's intent before dispatch and its outcome before the next write. On an unknown outcome, it stops unless idempotency or an outcome lookup makes a retry safe.
\end{enumerate}
Properties 1 and 5 provide the safety goal of \S\ref{sec:contract}, property 2 isolation, and properties 3 and 4 composability. Compatibility follows from the proxy exposing each tool's original interface (\S\ref{sec:design-arch}), and realism depends on when exact reconstruction is possible (\S\ref{sec:information}). The properties do not guarantee a consistent snapshot, the correctness of arbitrary handler code, simulation of hidden service behavior, or atomic or exactly-once execution across services.

\section{Limits of Observational Equivalence}
\label{sec:information}

Ideally, virtualized execution is \emph{observationally equivalent} to real execution: for any sequence of tool calls, the agent observes the same responses as if the calls had run against real services, including dependent reads, query membership and ordering, response metadata, and errors, while speculative writes stay private. Identifier values and timestamps need not match; objects and references must instead correspond under the mapping from speculative to real identifiers. Equivalence covers only what the agent observes through tools, not hidden downstream effects or real-world timing.

Exact equivalence is an ideal, not a guarantee, for two reasons. \emph{Limited knowledge} arises when handler developers lack a service's internal semantics, such as ranking or business rules; overcoming it requires that knowledge. \emph{Limited information} arises even for service owners when the tool interface does not expose the state a speculative response depends on; overcoming it requires additional observations.
We call both \emph{interface-relative limits}: a richer interface exposing the needed state or semantics could remove them.

\subsection{Where Equivalence Breaks Down}
\label{sec:information-examples}

\para{Incomplete live responses (limited information).} Suppose a folder listing returns the first ten files in name order and the agent speculatively deletes the first. Removing it leaves nine entries, but the correct page also includes the unseen eleventh file. Neither that response nor its opaque continuation token reveals this file, so no handler can recover it from that response alone, even knowing the ordering rule exactly.

\para{Unknown service semantics (limited knowledge).} A handler may know that a newly created document matches a search query without knowing where the service's private ranking would place it. Access to every candidate document does not help without the ranking semantics.

\para{Unexecuted service computation (limited knowledge).} Some responses depend on business rules, authoritative write-time values, or background processing that speculation deliberately avoids. A business application, for example, may compute a price using private rules that neither its tool schema nor its exposed records reveal. Exact reconstruction then requires service cooperation or an exact model of that computation.

The first example lacks observable state; the other two lack knowledge of service behavior. We now formalize the information requirement, assuming known service semantics. The result tells a handler developer which path of \S\ref{sec:design-reads} a read can take: reconcile it if the available observations determine the answer, read more if additional permitted observations would, and otherwise approximate or reject.

\subsection{When Exact Reconstruction Is Possible}
\label{sec:information-condition}

Let $B$ be the live service state, $E$ a fixed sequence of speculative effects, and $q$ the read being reconstructed. The correct response is $q(B\oplus E)$, where $\oplus$ applies the modeled effects in order. Let $I(B)$ be the observations, including supporting reads, that a fixed, permitted read strategy obtains from a \emph{coherent view} of $B$, i.e., one in which all observations reflect the same live state. \emph{Allowed} states are those consistent with the service's schema and invariants. We assume a deterministic service model and compare identifiers under the speculative-to-real mapping.

\begin{proposition}[Observational sufficiency]
\label{prop:observational-sufficiency}
For fixed $q$, $E$, and $I$, exact reconstruction is possible for every allowed live state if and only if, for all allowed states $B_1$ and $B_2$,
\[
I(B_1)=I(B_2)\ \Longrightarrow\ q(B_1\oplus E)=q(B_2\oplus E).
\]
\end{proposition}

The condition is deliberately simple: it is the standard requirement that an answer be determined by the available observations. Its value is that it turns ``can this read be virtualized exactly?'' into a question a developer can check: does the interface distinguish every pair of live states that need different speculative responses? The proposition assumes that the handler knows $q$ and $\oplus$. Under limited knowledge, the condition may hold, yet the handler cannot compute the answer, because it cannot evaluate $q$ or $\oplus$ as the service would.

The pagination example violates this condition. Suppose a listing returns only its first item, and consider live states $[a,b]$ and $[a,c]$ with $b\neq c$. Both expose $[a]$, yet after deleting $a$, the correct responses are $[b]$ and $[c]$; no handler can return both from one observation. Additional reads resolve the ambiguity only if they expose the missing records coherently; independently fetched pages may reflect intervening changes.

\para{Correctness of effect-based reconciliation.} The proposition says when a correct response exists; \sys's handlers compute it by applying effects to live data.\footnote{Full statements and proofs appear in \supp{S1}.} This is correct if the handler (i) reads, from one coherent view, every live record and field that the read and its relevant effects depend on; (ii) includes every speculative effect that can change the read; and (iii) implements the service's state transitions and query semantics correctly. By induction over the effects, the reconstructed state then agrees with the post-effect service state on everything the read depends on. These conditions are sufficient, not necessary: an exact count after an insert needs only the original count and whether the new record matches the filter. Neither result proves equivalence for arbitrary call sequences or shows that hidden semantics can be inferred.

\subsection{Beyond Exact Equivalence}
\label{sec:information-beyond}

\sys provides bounded supporting reads, not a general planner that discovers sufficient observations. When neither the available observations nor the handler's knowledge of the service suffices, as for some calls to \numlimited{} of the \numtools{} deployed tools (\S\ref{sec:eval-fidelity}), the handler must choose between approximating and rejecting. Rejecting every inexact read would exclude many workflows from tuning, yet the acceptability of approximation cannot be assumed. A different search order may leave task success unchanged, whereas a wrong identifier, missing object, or false success can invalidate dependent calls, and in training or evaluation even small differences may change rewards or learned behavior. We therefore distinguish \emph{tool-level fidelity}, measured against real responses, from \emph{agent-level utility}, measured through task outcomes; the relationship between them must be established empirically. \S\ref{sec:eval-benefits} shows that, despite these approximations, tuning with virtualized tools yields better agents than tuning with mocks.

\section{Implementation and the \sdk}
\label{sec:sdk}
\label{sec:sdk-impl}
\label{sec:sdk-boundary}

In \app, \sys consists of the shared runtime and C\# handlers for communication, calendar, document, file, and business-record tools across \nummcp{} tool servers (\S\ref{sec:evaluation}).

\para{Handlers.} A handler registers its tools' schemas and read/write classification, the effects each write produces, the reads those effects can change, the reference fields that carry identifiers, the supporting reads it may issue, and which writes may commit. The runtime uses this registration to route and validate calls and to supply each handler with session state and relevant effects. Handlers also encode relationships the runtime cannot infer; for example, a mail handler preserves a draft's fields across partial updates and recognizes the draft's identifier under each tool schema's field name.

\para{Authority and isolation.} Supporting reads use scoped capabilities with deadlines and budgets, and commit uses a write path separate from speculative execution. The runtime independently validates the caller's credentials and the caller's authority at the service. These controls govern the runtime's dispatch paths but do not sandbox handlers, which are trusted code and may have network access of their own. Keeping writes private therefore also depends on correct read/write classification (\S\ref{sec:contract}).

\para{Governance.} Session logs contain customer data, so \app stores them in Microsoft's Substrate Data Store (SDS) within the customer's compliance boundary and deletes them after a fixed retention period. Logs remain scoped to the user whose session produced them and are used (e.g., for scoring and telemetry) only on that user's behalf. Tenant administrators choose which commit-eligible tools may commit, leaving the rest speculative, and \app audits every commit.

\para{The \sdk.} In \app, our team writes every handler, but for third-party services we often lack the semantics that exact virtualization requires: the limited-knowledge obstacle of \S\ref{sec:information}. Service owners know those semantics, so we extracted the tool-agnostic runtime into a standalone .NET \sdk that hosts handlers behind MCP tool interfaces with the same authority controls as production. It provides session management, effect recording, call ordering and deduplication, identifier mapping, persistence, and ordered commit; a service owner writes only the handler (a median of \handlermedian{} lines per tool server in our deployment; \S\ref{sec:eval-generality}). We validated the \sdk by reimplementing several production handlers on it and confirming that they behave like the originals. Any MCP-compatible agentic system, including \app, can then use the virtualized tools with the guarantees of \S\ref{sec:design-properties}.

\para{Use of coding agents.} Microsoft engineers used coding agents to develop \sys as part of their usual development process. Engineers designed and coded the runtime abstractions, the effect model, and the handler interface. Engineers and coding agents together drafted and tested handler code based on tool schemas and service documentation.

\section{Experience and Evaluation}
\label{sec:evaluation}

\sys has run in production in \app since February 2026. In November 2026, in one tenant, it served 12.28 million virtualized tool calls (409K per day on average; median 327K, peak 1.18M) from 2.06 million sessions (69K per day; median 58K, peak 221K).

Writes are frequent enough that read-only virtualization would not suffice: 10.1\% of calls are writes, and 25.8\% of sessions contain at least one. Sessions are short: a session averages 5.95 calls (median 3, 99th percentile 34) and spans 309\,s from first to last call (median 43\,s).

Drawing on this deployment and on controlled experiments, we ask whether virtualized tools help tuning and inference (\S\ref{sec:eval-benefits}), how virtualization affects tool latency in production agent workloads (\S\ref{sec:eval-performance}), and how much service-specific code it requires and where observational equivalence breaks down (\S\ref{sec:eval-generality}). We close with lessons from the deployment (\S\ref{sec:lessons}).

\subsection{Benefits for Tuning and Inference}
\label{sec:eval-benefits}
\label{sec:eval-q1}

\sys's key operational benefit, new to \app, is that tuning and inference-time search can use read and write tools together without affecting real services. Without it, \app could not explore alternative writes during search, and tuning would rely on mocks, emulators, or isolated test environments (\S\ref{sec:related-work}). These substitutes may miss parts of a service's behavior, such as its search semantics, defaults, and failures. They also capture data at one point in time: a mock's data grows stale as users add messages, meetings, and documents, and its behavior drifts as the service evolves~\cite{histor2026,chen2022hapi,chen2022modelchange}, so agents tuned against it learn from an outdated view. We quantify these benefits with two tuning experiments and one inference experiment.

\begin{table}[t]
\centering
\small
\begin{tabular}{@{}llrrr@{}}
\toprule
Tuning & Metric & Base & Mock & Virtualized \\
\midrule
Model & Task pass rate (\%) & 58.3 & 66.7 & 83.3 \\
      & Rubric pass rate (\%) & 76.4 & 77.8 & 91.7 \\
\midrule
Skill & Task pass rate (\%) & 35.8 & 38.2 & 48.0 \\
      & Rubric pass rate (\%) & 65.0 & 72.3 & 78.4 \\
\bottomrule
\end{tabular}
\caption{Held-out, real-tool evaluation of the base agent and of agents tuned with mocks and with virtualized tools.}
\label{tab:eval-tuning}
\end{table}

\subsubsection{Benefits for Tuning}
Each tuning experiment tunes the same starting agent twice, once with vendor-built mocks and once with \sys's virtualized tools. It then evaluates the base and both tuned agents on held-out tasks with real tools, as at inference (Table~\ref{tab:eval-tuning}). The \emph{task pass rate} is the percentage of held-out tasks completed with every rubric criterion passed; the \emph{rubric pass rate} is the mean percentage of criteria passed.

\upara{Model tuning:}
We fine-tune LoRA adapters~\cite{hu2022lora} with rubric-reward reinforcement learning~\cite{gunjal2025rubrics}, in which a grader scores each trajectory against the task's rubric. The agent, built by an HR customer, coordinates employee onboarding with calendar and messaging tools: it reads the latest onboarding request in a group chat, finds the relevant calendar event, picks the earliest available time, updates only the requested fields, and posts one verified confirmation. We use 108 tasks within the agent's scope, each with six rubric criteria. Tasks differ in chats, events, and dates and include corrections, conflicting events, ambiguous identities, time-zone differences, and stale confirmations. We tune on 96 tasks (86 for training, 10 for internal validation) and evaluate on the remaining 12 against the real services, three times on each task. The agent uses MAI-Code-1.1-Flash and is tuned for one epoch, once with virtualized Outlook (calendar) and Teams (messaging) tools and once with vendor-built mocks (\Supp{S8}).  

\para{Results.} The model tuned with \sys completes 10 of 12 tasks (83.3\%), versus 8 (66.7\%) for the mock-tuned model and 7 (58.3\%) for the base model: a 25.0-point gain over the base model, three times the 8.3-point gain from mocks. The gap is larger in rubric pass rate: virtualized tuning raises it by 15.3 points, to 91.7\%, whereas mocks raise it by 1.4 points.

\upara{Skill tuning:}
Skill tuning refines a skill iteratively~\cite{khattab2024dspy,agrawal2025gepa}. In each iteration, the agent runs the current skill on the training prompts, executing its tool calls; an optimizer model then revises the skill's instructions based on the rubric scores and feedback.
We use 10 scenarios from an internal enterprise benchmark, such as inbox triage, leadership pre-reads, and out-of-office handoffs, spanning Outlook mail and calendar, Teams, SharePoint, and OneDrive. Each scenario has a skill that instructs the agent how to perform it, six training prompts, six held-out prompts, and a rubric of five or six criterion groups; rubrics are generated before tuning and fixed throughout. Tuning and evaluation use GPT-6.1 Sol: each skill is tuned with its six training prompts and evaluated with its six held-out prompts on real services, three times per prompt (\Supp{S8}). 

\para{Results.} Tuning with mocks raises the average task pass rate from 35.8\% to 38.2\% (a 2.4-point gain); tuning with virtualized tools raises it to 48.0\% (a 12.2-point gain).\footnote{Task pass rates are low because the tasks are complex and a run passes only if every rubric criterion passes; model tuning could raise them further.} In rubric pass rate, virtualized tuning gains 13.4 points (65.0\% to 78.4\%), 1.8$\times$ the 7.3-point gain from mocks. Virtualized tuning leads mock tuning on all 10 scenarios.

\upara{Why virtualized tools help tuning:}
Agents tuned with virtualized tools gather evidence more thoroughly and act on it more carefully. We attribute this to the mocks' limited data and to a structural asymmetry. A mock must reimplement how the service answers {\em every} read over its limited state, whereas a virtualized read is answered by the real service on live state, and the handler merges only the session's own effects. Mocks therefore diverge where reimplementing reads is hard.

\para{Content and search.} A mock can serve a snapshot of a live tenant's content, but a bounded snapshot cannot capture all relevant properties of the live data. Moreover, the mock's search cannot reproduce the service's matching and ranking, whereas virtualized searches run in the service itself. On three skill-tuning scenarios, skills tuned with virtualized tools lead by 23--30 points on the evidence-retrieval criteria. For example, in a leadership pre-read task, they correctly retrieve a prior presentation that mock-tuned skills report as unknown.

\para{Data transformations.} A mock must apply every transformation the service performs on the data it returns. The model-tuning mock relabels time zones without converting times, which may explain why, on two tasks, the mock-tuned model retrieved an existing 10:00--11:00 busy interval yet scheduled the meeting at 10:00. Under virtualization, existing events come from the service already converted; a handler converts only events the session created or changed.

\para{Validation and errors.} A mock must also reproduce how the service rejects invalid requests. The model-tuning mock silently restarts a listing on a malformed pagination cursor, so requests that fail in production succeed in tuning. Virtualized reads forward such requests to the service and return its errors.

These gaps stem from the mocks' limited data and the difficulty of reimplementing a service's read path, not from a lack of effort: we hired experts familiar with the real tools to build and test the mocks, yet the mocks still diverged from the real services. Virtualization is not free of modeling either: handlers can err on the objects the session changes, and search remains hardest even for this narrower task (\S\ref{sec:eval-fidelity}). But a mock faces that difficulty on every query, whereas a handler faces it only on queries that the session's writes affect.

\vspace{-0.05in}
\subsubsection{Benefits for Inference}
We evaluate virtualization for inference-time search on 600 tasks from AutomationBench~\cite{shepard2026automationbench}, a benchmark of cross-application business workflows, using GPT-5.6 Sol (xHigh). Inference acts on the user's real services, so mocks are not an option; we instead compare two MCTS configurations, both on real tools. (1) \emph{With virtualization}, search explores alternative trajectories while keeping each branch's writes private to that branch. (2) \emph{Without virtualization}, search pauses at each write: a verifier selects one branch based on its execution so far, that branch's pending write is committed (with simulated user approval), competing branches are discarded, and search resumes from the resulting state. This follows the search-and-commit approach of online Monte Carlo planning~\cite{silver2010monte}. As a baseline, \emph{single-shot} inference executes one trajectory without search. We report pass@1, the fraction of tasks that the final selected trajectory completes, averaged over three runs and, for single-shot inference, over five samples per task.

\para{Results.} Single-shot inference achieves 43.7\% pass@1. MCTS without virtualization improves this only to 48.6\%, whereas MCTS with virtualization reaches 77.0\%, 28.4 points higher. Committing at each write thus forfeits 85.3\% of the gain that virtualized search achieves over single-shot inference (4.9 of 33.3 points retained). Effective inference-time search depends on exploring the consequences of alternative writes before committing.

\subsection{Runtime Performance}
\label{sec:eval-performance}
\label{sec:eval-q3}

We first use microbenchmarks to measure the cost of each request path, and then measure end-to-end tool latency on production trajectories.

\upara{Microbenchmarks:} We measure latency in two configurations: {\em production}, where \app keeps effect logs and session metadata in SDS (\S\ref{sec:sdk-impl}), a per-user store chosen for compliance rather than latency; and {\em in-memory}, a non-production configuration that keeps them in process memory to isolate virtualization's own cost. We pair each virtualized request with a real call and report the median of the matched latency ratios, with its 95\% confidence interval from 2,000 bootstrap resamples. Timing excludes setup, history preload, verification, and cleanup (\suppref{S6}).

\para{Workloads.} Each workload exercises one request path against the equivalent real call. The \emph{write} workload issues Outlook \tool{SendEmail} in an empty session, then discards it; the real call sends the message. The \emph{commit} workload commits 15 single-email sends. Read workloads follow the three paths of \S\ref{sec:design-reads}, with session histories of 0 to 1,000 effects. The \emph{effect-local} workload gets an Outlook draft that exists only in the session; the real call gets a real draft. The \emph{baseline-preserving} workloads use \tool{Outlook\_Get} and \tool{OneDrive\_Get}, with histories of 1\,KiB draft creations or uploads that leave the target object unchanged. The \emph{read-amplified} workload uses \tool{Outlook\_List} to request 100 messages from a folder of 110. A history of $n$ effects holds $n-1$ subject updates followed by a deletion on the first page, so filling the virtual page needs item 101 from a second native call; the real call lists the unchanged folder.

\begin{figure}[t]
\centering
\includegraphics[width=0.92\columnwidth]{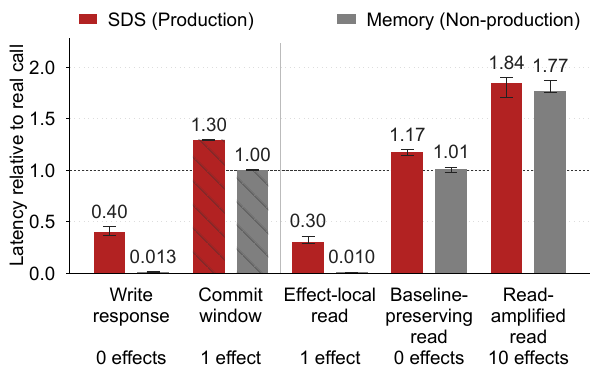}
\vspace{-0.15in}
\caption{Latency of each request path relative to the real call (dashed line at 1): medians with 95\% bootstrap intervals. Commit is relative to its own native dispatch.}
\vspace{-0.1in}
\label{fig:runtime-performance-relative}
\end{figure}

\begin{figure}[t]
\centering
\includegraphics[width=0.85\columnwidth]{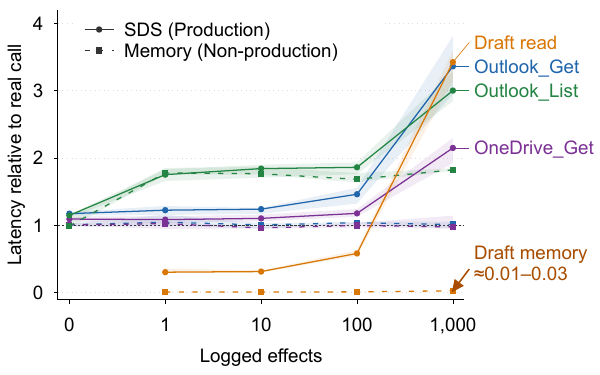}
\vspace{-0.15in}
\caption{Read latency relative to the real call (dashed line at 1) as history grows: medians with 95\% bootstrap bands.}
\label{fig:runtime-performance-history}
\vspace{-0.15in}
\end{figure}

\tpara{Virtualized writes are cheaper than real writes.}
Virtualization cuts median matched latency for \tool{SendEmail} by 60.3\% with SDS and by 98.7\% in memory (ratios 0.397 and 0.013; Figure~\ref{fig:runtime-performance-relative}): median latencies are 354.0 and 11.5\,ms, versus 923.1\,ms for real sends. The savings come from deferring work:
a real call returns once the service accepts the message, a virtualized call returns a simulated acknowledgment, and an uncommitted write never pays its native cost.

\tpara{Commit adds little beyond its native dispatch and SDS overhead.}
We split each commit into native-dispatch time and the runtime work around it, which includes state access, checkpointing, and orchestration. Runtime work accounts for 0.6\% of commit latency in memory and 22.9\% with SDS: relative to its own native dispatch, a commit has a median ratio of 1.002 in memory and 1.296 with SDS.

\tpara{Effect-local reads are much faster than real reads.}
In memory, reading the speculative draft at one effect takes a median of 8.2\,ms, versus 815.2\,ms for a real draft (ratio 0.010), and the ratio stays below 0.028 at every history size. With SDS, latency falls by 69.6\%, 68.7\%, and 41.8\% at 1, 10, and 100 effects. At 1,000 effects, however, the SDS advantage reverses (ratio 3.42): the runtime must retrieve and process the full persisted history before reconstructing the draft. Such long histories are far beyond what production sessions reach: the 99th-percentile session issues only 34 tool calls in total.

\tpara{Baseline-preserving reads match the real call in memory.}
In memory, median ratios stay between 0.976 and 1.011 from zero to 1,000 effects. With SDS, they grow from 1.17 to 3.36 for email (\tool{Outlook\_Get}) and from 1.09 to 2.15 for files (\tool{OneDrive\_Get}) (Figure~\ref{fig:runtime-performance-history}). The growth thus comes from reading persisted state, not from reconciliation.

\tpara{Read-amplified reads pay for the extra page they fetch.}
The deletion leaves 99 survivors on the first native page, so the handler fetches a second page for item 101. Two native dispatches instead of one roughly double latency: at 10 effects, the median ratio is 1.77 in memory and 1.84 with SDS. In memory, the ratio stays flat (1.82 at 1,000 effects), so the extra cost is the second page, not reconciliation; with SDS, it rises to 3.00 as reading persisted history adds cost. Because the deletion falls on the requested page, the second fetch is inherent to the page contract (\S\ref{sec:information}), though other query strategies or a relaxed contract could make it cheaper.

\upara{Latency in production:}
The microbenchmarks show that virtualization speeds up some operations and slows others, so its net effect depends on the mix of calls that real agents issue.

\para{Workload.}
We analyze 548 agent trajectories from a production skill-tuning job in \app, similar to the one in \S\ref{sec:eval-benefits}. They contain 2,484 \emph{Office-tool} calls, i.e., calls to Outlook, Teams, and SharePoint (\Supp{S7}).
Each trajectory has an analysis phase that mostly issues baseline-preserving reads, an action phase that issues writes, and an evaluation phase with mostly effect-local and read-amplified reads. Of all calls, 22.1\% are writes and the rest are reads: 30.0\% effect-local, 32.9\% baseline-preserving, and 15.1\% read-amplified. We measure each trajectory's tool latency with \sys in production and with real tools by replay.

\begin{figure}[t]
\centering
\includegraphics[width=0.85\columnwidth]{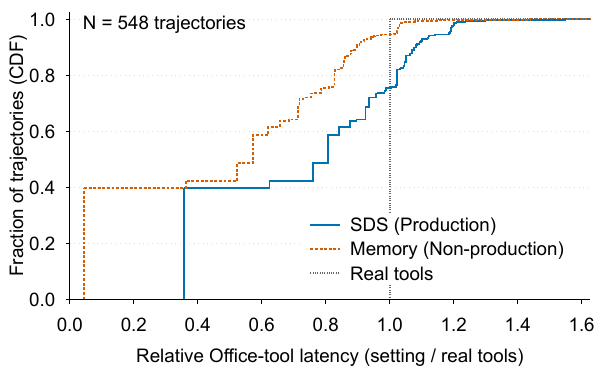}
\vspace{-0.15in}
\caption{CDF over 548 production trajectories of Office-tool latency relative to real tools (dashed line at 1).}
\label{fig:eval-trajectory-cdf}
\vspace{-0.15in}
\end{figure}

\tpara{Virtualization reduces tool latency in production.}
With SDS, mean Office-tool latency per trajectory is 11.0\% lower than with real tools, even though baseline-preserving and read-amplified reads are 17\% and 84\% slower than real calls. The call mix explains why: writes and effect-local reads make up 52\% of calls and are 61\% and 69\% faster, saving 32.2\% of real-tool latency, while the slower reads add back only 21.2\%. Virtualization thus need not speed up every operation to reduce total tool time. The savings extend to most trajectories: with SDS, 76\% of trajectories have lower Office-tool latency than with real tools, and the 95th-percentile and maximum relative latencies are 1.19$\times$ and 1.55$\times$ (Figure~\ref{fig:eval-trajectory-cdf}).

\tpara{Removing persistence cost increases the savings.}
In memory, virtualization reduces mean Office-tool latency by 32.7\% and lowers it for 94.5\% of trajectories, with a median reduction of 42.8\% and 95th-percentile and maximum relative latencies of 1.02$\times$ and 1.44$\times$ (Figure~\ref{fig:eval-trajectory-cdf}). Writes and effect-local reads are 93\% and 99\% faster, saving 47.6\% of real-tool latency, while baseline-preserving and read-amplified reads add back only 0.3\% and 14.5\%.

\subsection{Implementation Footprint and Fidelity}
\label{sec:eval-generality}
\label{sec:eval-q2}

As of November 2026, \sys virtualizes \numtools{} tools (\numreadtools{} read, \numwritetools{} write) across \nummcp{} tool servers. Each virtualized tool server mirrors an existing MCP server, so \app can switch transparently between real and virtualized tools. Table~\ref{tab:eval-summary-stats} summarizes the footprint and fidelity limits.

\begin{table}[t]
\centering\footnotesize
\begin{tabular}{@{}lr@{}}
\toprule
\textbf{Metric} & \textbf{Value} \\
\midrule
Tool servers / tools & \nummcp{} / \numtools{} \\
\quad Read / write tools & \numreadtools{} / \numwritetools{} \\
\midrule
Shared code and configuration (LOC) & 26,967 \\
Service-specific handlers (LOC) & 41,707 \\
\quad Per tool server, median (90th pct.) & \handlermedian{} (4,625) \\
\quad Per tool, amortized & 58.5 \\
\midrule
Tools with interface-relative limits & \numlimited{} (\pclimited\%) \\
\quad of which search tools & \numsearchlimited{} \\
\bottomrule
\end{tabular}
\caption{Virtualization footprint and fidelity limits in \app (breakdown in \Supp{S4}).}
\label{tab:eval-summary-stats}
\vspace{-0.15in}
\end{table}

\tpara{A new tool server needs little handler code.}
The shared code ($\approx$27K lines), including the runtime that implements the mechanisms of \S\ref{sec:design}, is written once for all tool servers. Service-specific handlers total $\approx$42K lines across \nummcp{} servers: a mean of 1.6K lines per tool server, or 58.5 per tool.

\tpara{Handler size depends on service semantics, not tool count.}
Handlers range from 12 to 7,801 lines, with a long tail (median \handlermedian, 90th percentile 4,625). Tool count does not predict handler size (Supplement Fig.~S1): SharePoint needs 7,801 lines for 34 tools, whereas Dynamics 365 needs 2,875 lines for 124 tools. Write-tool count correlates positively with handler size but explains only 23\% of its variance in a linear fit. In our experience, handler size instead tracks how many reads each write affects and how complex their merges are.

\tpara{Write-to-read dependencies are common.}
We identified 991 write-to-read dependencies; a write tool that affects any read tool affects a median of nine, as when creating an object changes later get, list, and search results. Reconciling a write with every read it affects is practical only when one handler models them together, which is why the tool server, not the individual tool, is the unit of virtualization (\S\ref{sec:design-arch}).

\tpara{Only \pclimited\% of tools hit the limits of \S\ref{sec:information}.}
\label{sec:eval-fidelity}
We manually inspected each tool's contract and handler for the interface-relative limits of \S\ref{sec:information}.
We identified \numlimited{} of the \numtools{} tools whose exact speculative response cannot always be reconstructed from recorded effects and live observations without additional service semantics or information. These limits assume no service modification and no native preview capability. We found no such limits for the remaining \numexact{} (\pcexact\%) tools (\Supp{S5}). Inspection thus finds exact reconstruction possible for most tools, although it does not by itself validate that every handler achieves it.

\tpara{Most limits arise from opaque search semantics.}
Search and indexing account for \numsearchlimited{} of the \numlimited{} tools (64\%), an instance of the unknown service semantics of \S\ref{sec:information-examples}. The other nine depend on service computation that has not run: backend computation (five), background processing (two), and authoritative write-time values (two) (Table~\ref{tab:eval-fidelity}). No tool is limited by information alone: wherever the interface lacked state, as in pagination, bounded supporting reads recovered it. All \numlimited{} limits thus stem from missing service semantics or unexecuted service computation, i.e., from limited knowledge (\S\ref{sec:information}).

\begin{table}[t]
\centering\footnotesize
\begin{tabular}{@{}p{0.33\columnwidth}p{\dimexpr0.67\columnwidth-2\tabcolsep\relax}@{}}
\toprule
\textbf{Category (\# tools)} & \textbf{Example} \\
\midrule
Opaque search/index semantics (16) & SharePoint \texttt{SearchDrive}: lexical matching does not reproduce native relevance ordering. \\
Opaque backend computation (5) & Dynamics 365 Sales \texttt{recalculate} \texttt{\_opportunity\_price}: repricing depends on native price lists and business rules. \\
Opaque background processing (2) & Dynamics 365 Service \texttt{check\_harvest\_} \texttt{status}: a speculative receipt provides neither the generated article nor its completion status. \\
Authoritative write-time values (2) & Dataverse \texttt{read\_query}: a buffered new row has no native \texttt{versionnumber} before it is saved. \\
\midrule
\textbf{Total (25)} & 3.5\% of virtualized tools \\
\bottomrule
\end{tabular}
\vspace{-0.1in}
\caption{Limits to observational equivalence, with one primary category per tool; limits apply to specific calls, not every call.}
\vspace{-0.1in}
\label{tab:eval-fidelity}
\end{table}

\tpara{Closing the remaining gaps requires service knowledge.}
Of the \numsearchlimited{} search tools, three reject the affected calls and 13 approximate, as modeled read-your-writes permits (\S\ref{sec:design-properties}): seven use predicate-aware lexical matching, and six retain partial or query-insensitive merges.
We have not separately measured how these approximations affect agents (\S\ref{sec:information-beyond}). Exact virtualization of all \numlimited{} tools needs service cooperation or an exact behavioral model (\S\ref{sec:information}), which service owners are best placed to provide through the \sdk (\S\ref{sec:sdk}).
\vspace{-0.1in}
\subsection{Lessons Learned}
\label{sec:lessons}
Our deployment and evaluation taught four lessons. First, mocks fall short through behavior, not only data: even a mock with audited data was more forgiving than the real services, and agents tuned against it learned habits that later failed. Second, virtualization's cost depends mainly on where session state lives, not on reconciliation: keeping logs in the compliant store that customer data requires costs far more than merging effects into responses. Third, writes and reads are tightly coupled, so the natural unit of virtualization is the tool server, not the tool. Fourth, in our deployment, exactness was limited by knowledge of service semantics, not by mechanism or interface information, which is why the \sdk targets service owners.

\vspace{-0.1in}
\section{Conclusion}
\label{sec:conclusion}
\vspace{-0.1in}

\sys makes live write tools safe for speculative execution by virtualizing their interfaces rather than the services behind them: writes stay in a session-private log, and reads merge that log into live responses. Because the live service stays authoritative for everything the agent has not changed, a handler models only how writes change later reads.

Deployed in Microsoft's \app, \sys virtualizes \numtools{} tools across \nummcp{} tool servers and served 12.28 million tool calls in one tenant in November 2026. Agents tuned with \sys outperform those tuned with mocks, keeping writes private raises tree search's pass@1 from 48.6\% to 77.0\%, and per-trajectory tool latency falls by 11\% in production tuning. Inspection finds exact reconstruction possible for \pcexact\% of tools; the rest need service semantics that owners can supply through the \sdk.

\newpage
\bibliographystyle{acm}
\bibliography{ref}

\appendix
\setcounter{section}{0}
\setcounter{table}{0}
\setcounter{figure}{0}
\renewcommand{\thesection}{S\arabic{section}}
\renewcommand{\thetable}{S\arabic{table}}
\renewcommand{\thefigure}{S\arabic{figure}}
\renewcommand{\para}[1]{\medskip\noindent{\bf #1}}
\newcommand{\pref}[1]{\S\ref{#1}}

\twocolumn[\begin{center}{\Large\bf Appendix: Supplementary Material}\end{center}\vspace{1em}]

\noindent This document supplements the paper with proofs, methodology, and data behind its claims. The paper is self-contained; references of the form \pref{sec:design} point to its sections.

\section{Proofs}
\label{sec:s-proofs}
This section gives the proofs sketched in \pref{sec:information-condition}.
\subsection{Observational Sufficiency}
\label{sec:s-sufficiency}
Fix a read $q$, a sequence of modeled effects $E$, a set $\mathcal B$ of possible live states, and a service model. Define the desired result $F_{q,E}(B)=q(B\oplus E)$, with identifiers compared under the mapping between speculative and real identifiers. Let $I:\mathcal B\rightarrow\mathcal O$ return the complete observation transcript of a fixed, permitted read strategy, including any supporting reads. The strategy may be adaptive but is fixed for this statement; its transcript contains all responses the handler uses. We assume the strategy observes a coherent logical state for the read.
\begin{proposition}[Observational sufficiency; Proposition~\ref{prop:observational-sufficiency} in the paper]
For this fixed model and strategy, a deterministic reconciliation function $R$ satisfying
\[
R(I(B),q,E)=F_{q,E}(B)\quad\text{for every }B\in\mathcal B
\]
exists if and only if
\[
\forall B_1,B_2\in\mathcal B:\quad
I(B_1)=I(B_2)\ \Longrightarrow\ F_{q,E}(B_1)=F_{q,E}(B_2).
\]
\end{proposition}
\begin{proof}
For necessity, suppose such an $R$ exists. If $I(B_1)=I(B_2)$, the deterministic function $R$ receives identical arguments for the two states and returns the same value. By correctness, this value equals both $F_{q,E}(B_1)$ and $F_{q,E}(B_2)$.
For sufficiency, assume the implication holds. For every observation $o$ in the image of $I$, choose any state $B_o$ such that $I(B_o)=o$, and define $R(o,q,E)=F_{q,E}(B_o)$. The implication guarantees that this definition does not depend on the choice of $B_o$. Define $R$ arbitrarily on observations outside the image of $I$. Then $R(I(B),q,E)=F_{q,E}(B)$ for every $B\in\mathcal B$.
\end{proof}
\noindent The result concerns existence, not effective computability, efficiency, or a developer's ability to discover service semantics. If a handler may choose among several supporting-read strategies, the criterion applies to each specified strategy; it does not assert that a single strategy works for every read. Characterizing all possible adaptive strategies would require a separate model of their allowed observations and costs. The result also assumes deterministic responses under a coherent state; nondeterministic or concurrently changing services require comparing response distributions or permitted outcomes instead.
\subsection{Partial-Page Indistinguishability}
\label{sec:s-partial-page}
\begin{proposition}[Partial-page indistinguishability]
If an interface reveals only the first item of an ordered collection and, optionally, whether more items exist, no handler using only that observation and a speculative deletion can always return the correct first item after the deletion, even when the ordering rule and the deleted identity are known.
\end{proposition}
\begin{proof}
Consider $B_1=[a,b]$ and $B_2=[a,c]$, where $a$ precedes $b$ and $c$, and $b\neq c$. Both states expose $[a]$ and, if available, the same indication that another item exists. After deleting $a$, the correct first items are $[b]$ and $[c]$. The handler receives identical observations and the same speculative deletion, so it must return the same answer in both states, which is wrong for at least one. Equivalently, these states violate the criterion of the observational-sufficiency proposition for the one-item listing. Exact reconstruction therefore requires additional observations or a restricted supported case; otherwise, the handler must approximate or reject.
\end{proof}
\subsection{Conditional Reconciliation Correctness}
\label{sec:s-projection}
Let $B$ map logical identities to records, including containment represented by parent or membership fields. Writes are modeled create, patch, delete, and move transitions; queries use lookup, selection, field projection, and known ordering. For query $q$ and relevant ordered effects $E_s^q$, let $D$ be a finite query-determining domain of records and fields. It includes membership, ordering, and aggregate dependencies, and all candidates that could enter a top-$k$ result after the effects. Write $\pi_D(B)$ for the corresponding live information.
\begin{proposition}[Conditional reconciliation correctness]
Suppose a handler obtains $\pi_D(B)$ at one coherent cut; $D$ is closed under the complete read and write dependencies of all effects in $E_s^q$; and every omitted session effect is disjoint from the dependency closure of $q$. If the handler correctly implements the declared transitions and query algebra, applying $E_s^q$ in order to $\pi_D(B)$ and evaluating $q$ yields $q(B\oplus E_s^q)$.
\end{proposition}
\begin{proof}
Initially, $\pi_D(B)$ agrees with $B$ on every identity and field that can affect $q$. Assume agreement on the dependency domain before the next relevant effect. A create adds the same logical identity and modeled fields; a patch updates the same supplied fields while preserving the preimage; a delete removes the same identity; and a move changes the same source and destination membership. Since $D$ is closed under each effect's complete read and write dependencies, all required preimages and resulting query dependencies remain represented, so agreement is preserved after each effect. By induction, the reconstructed state agrees with $B\oplus E_s^q$ on everything needed to evaluate $q$. Omitted effects are disjoint from the query's dependency closure and cannot change the result. Correct evaluation of the declared query algebra yields $q(B\oplus E_s^q)$.
\end{proof}
\noindent These assumptions are sufficient, not necessary. A count query, for example, may be determined by an aggregate and a known membership change without retrieving every underlying record. The result also does not establish that real handlers satisfy the assumptions or that separate live reads observe a stable snapshot.
\section{Commit Recovery}
\label{sec:s-commit}
Commit records intent before dispatching each write, and records the outcome, including any real identifiers, before dispatching the next write (\pref{sec:design-commit}). Table~\ref{tab:s-crashes} follows from this ordering: for each failure window, it lists what \sys durably knows and the recovery it permits. Commit is therefore prefix-exact for known outcomes.
\begin{table*}[t]
\centering \small
\begin{tabular}{p{0.25\textwidth}p{0.31\textwidth}p{0.34\textwidth}}
\toprule \textbf{Failure point} & \textbf{Durable knowledge} & \textbf{Permitted recovery} \\
\midrule Before intent is recorded & The write has not been dispatched. & The write remains unattempted. \\
Failure with confirmed no effect & Earlier successes form a known prefix. & Stop and report the outcome. \\
After intent, before known outcome & The remote effect is uncertain. & Retry if the service provides idempotency or an authoritative outcome lookup; otherwise mark the session indeterminate and stop. \\
After success, before durable recording & Local evidence is incomplete; indistinguishable from the previous row. & Same as the previous row; never blindly replay. \\
After durable success & Result and mappings are retained. & Continue with the next write. \\
\bottomrule
\end{tabular}
\caption{Commit failure windows and permitted recovery actions.}
\label{tab:s-crashes}
\end{table*}
\section{Cases of Read Reconstruction}
\label{sec:s-cases}
Whether a read can be reconstructed depends on its arguments, the pending effects, and the available observations, not merely on its tool name. Table~\ref{tab:s-frontier} summarizes the three reconstructible read paths and the fallback that the paper describes in \pref{sec:design-reads}.
\begin{table*}[t]
\centering\small
\begin{tabular}{p{0.14\textwidth}p{0.27\textwidth}p{0.26\textwidth}p{0.23\textwidth}}
\toprule
\textbf{Case} & \textbf{Available information} & \textbf{Handler behavior} & \textbf{Example} \\
\midrule
Private state is sufficient & Recorded effects determine the answer. & Construct the response locally. & Get a draft created in the session. \\
Live response is sufficient & The live response and effects determine the answer. & Reconcile the response with effects. & Patch a known object with a complete baseline. \\
More reads can help & Additional permitted reads supply the missing data consistently. & Read more, then reconcile. & Refill a page after a deletion. \\
Interface is insufficient & Required values or behavior remain unavailable. & Approximate if useful; otherwise reject. & Rank a new item without the service's ranking semantics. \\
\bottomrule
\end{tabular}
\caption{Four cases for reconstructing speculative reads.}
\label{tab:s-frontier}
\end{table*}

\section{Implementation Footprint}
\label{sec:s-footprint}

\para{Counting method.} LOC counts nonblank, noncomment source lines and configuration assets. Handler LOC excludes separately owned helpers, inherited code, the runtime, registration, and tests.

\para{Breakdown.} Table~\ref{tab:s-loc} expands the paper's Table~\ref{tab:eval-summary-stats}. Registration and configuration are mostly schema declarations.

\begin{table}[t]
\centering\small
\begin{tabular}{@{}lr@{}}
\toprule
\textbf{Component} & \textbf{LOC} \\
\midrule
\textbf{Shared code and configuration} & \textbf{26,967} \\
\quad Runtime and catalog & 6,080 \\
\quad Provider and domain support & 8,809 \\
\quad Registration and configuration & 12,078 \\
\textbf{Service-specific handlers} & \textbf{41,707} \\
\quad Per tool server: mean / median / 90th pct. & 1,604 / 598 / 4,625 \\
\quad Per tool, amortized & 58.5 \\
\midrule
\textbf{Total} & \textbf{68,674} \\
\bottomrule
\end{tabular}
\caption{Implementation footprint of tool virtualization in \app.}
\label{tab:s-loc}
\end{table}

\begin{figure*}[t]
\centering
\includegraphics[width=\textwidth]{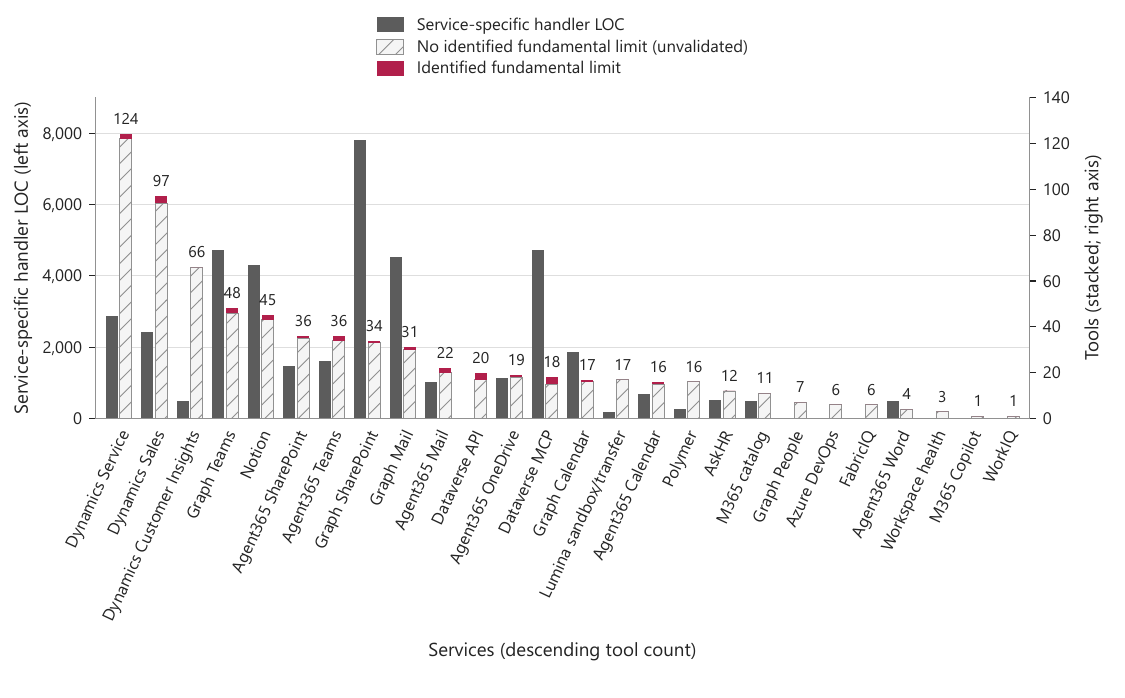}
\caption{Service-specific handler LOC (bars, left axis) and tool count (stacked bars, right axis) for each of the 26 tool servers, ordered by descending tool count. Tool bars mark tools with an identified fundamental limit to exact reconstruction (\S\ref{sec:s-fidelity}).}
\label{fig:s-service-loc}
\end{figure*}

\para{Per tool server.} Figure~\ref{fig:s-service-loc} shows handler LOC and tool counts for each of the 26 tool servers. The 713 tools comprise 398 reads and 315 writes. Handlers range from 12 to 7,801 lines; the largest serves Graph SharePoint (34 tools), whereas the 124 tools of Dynamics 365 Service need only 2,875. Small handlers serve read-only tool servers or inherit code.

\section{Fidelity Limits}
\label{sec:s-fidelity}

\para{Identification method.} We identified interface-relative limits by inspecting each tool's contract and handler. A tool is listed if, for some invocation and pending effect history, its exact speculative response cannot be reconstructed from recorded effects and live observations without additional service semantics or information. The list excludes implementation-only restrictions and does not claim universal impossibility; limits apply to specific invocations, not to every call of a tool.

\section{Runtime Methodology}
\label{sec:s-runtime}

\para{Pairing and statistics.} Each virtualized request is paired with a real call in the same arm. We report medians of the matched virtualized/real latency ratios, not ratios of aggregate medians. Intervals are 95\% bootstrap intervals from 2,000 resamples of temporal blocks, which preserve temporal correlation in service latency. Timing excludes setup, history preload, verification, and cleanup.

\para{Cohorts.} The write, commit, and list experiments run both configurations on identical binaries, selected by a single flag, and alternate configuration order across temporal blocks. The draft-read and point-read experiments combine cohorts measured on different dates and builds, so their SDS/memory gaps are descriptive, not controlled comparisons.

\para{List workload.} \tool{Outlook\_List} requests 100 messages from an owned folder of 110 synthetic messages, with 25 matched pairs per configuration at each of six history sizes ($n\in\{0,1,10,100,500,1000\}$) in five temporal blocks. At history size $n>0$, we buffer $n-1$ subject updates and then delete item 50, so the final view always lacks exactly one message and a full page needs item 101 from the next native page. We validate each ordered response against a two-page native oracle: all 299 completed responses match (one request hit an upstream timeout).

\section{Production Workload}
\label{sec:s-workload}

\para{Trajectories.} The 548 trajectories come from a production skill-tuning job in \app and span 10 task families and 60 prompt variants. Each has an analysis, an action, and an evaluation phase. We count only explicit Office-tool calls, excluding LLM inference, local tools, generic SQL, and orchestration. Table~\ref{tab:s-phases} breaks down the 2,484 calls by request path and phase.

\begin{table}[t]
\centering\small
\begin{tabular}{@{}lrl@{}}
\toprule
\textbf{Request path} & \textbf{Share of calls} & \textbf{Phases} \\
\midrule
Write & 22.1\% & Action \\
Effect-local read & 30.0\% & Evaluation \\
Baseline-preserving read & 32.9\% & Analysis, evaluation \\
Read-amplified read & 15.1\% & Analysis, evaluation \\
\bottomrule
\end{tabular}
\caption{Office-tool calls by request path. By phase, the 2,484 calls comprise 1,039 analysis, 548 action, and 897 evaluation calls.}
\label{tab:s-phases}
\end{table}

\para{Latency measurement.} We measure each trajectory's Office-tool latency with virtualized tools (SDS) in production and with real tools by replaying it. The per-path ratios reported for production trajectories in \pref{sec:eval-performance} are means over many tools and payloads, so they need not match the single-tool microbenchmark medians reported in the same section.

\section{Tuning Experiments}
\label{sec:s-tuning}

Both experiments tune the same starting agent twice, once with vendor-built mocks and once with tools virtualized by \sys, and evaluate the base and both tuned agents on held-out tasks against the real services (\pref{sec:eval-benefits}). The \emph{task pass rate} is the percentage of held-out tasks that pass every rubric criterion; the \emph{rubric pass rate} is the mean percentage of criteria passed.

\subsection{Skill Tuning}
\label{sec:s-skill}

\para{Scenarios.} The 10 scenarios, drawn from an internal enterprise benchmark, are executive command center, inbox triage, leadership pre-read, cross-org leadership brief, week in review, topic or relationship briefing, performance and exception analytics, cited decision brief, delegated memo and deck, and out-of-office leadership handoff. Each scenario has a skill, six training prompts, six held-out prompts, and a rubric shared by tuning and evaluation.

\para{Mocks.} The mocks are vendor-built executable implementations of the same tools that serve a frozen snapshot of tenant data.

\para{Evaluation.} Tuning and evaluation use GPT-6.1 Sol. We run each held-out prompt three times for the base skill and for each tuned skill (540 runs). Evaluation uses the real services, so the held-out prompts forbid service writes and ask the agent to propose them for approval instead. Ungraded runs are excluded, not scored as zero; we average graded runs within each prompt and then over prompts.

\para{Where the gap arises.} Virtualized tuning leads on all 10 scenarios. The largest differences are on evidence retrieval: the retrieval rubric favors virtualized tuning by 30.0, 28.2, and 23.0 points in topic briefing, performance analytics, and the cited decision brief. In topic briefing, skills tuned with virtualized tools check the next preparation meeting rather than only past ones. In the leadership pre-read, they open the prior presentation and follow its structure; mock-tuned skills report the template as unknown, failing this criterion in 13 runs versus one.

\subsection{Model Fine-Tuning}
\label{sec:s-model}

\para{Tasks.} The tasks are generated variations of the onboarding-coordination workflow, with synthetic chats, calendar events, dates, locations, and meeting durations. Of the 96 tuning tasks, 12 are straightforward and 84 add one complication: a late correction, a lookalike event, pagination, a time-zone difference, or an obsolete confirmation. The 12 test tasks, fixed before the comparison, are two instances of each of six families that combine three complications. Tuning tasks use UTC and India time; some test tasks use Tokyo time.

\para{Training.} Both arms start from MAI-Code-1.1-Flash and run one job of rubric-reward reinforcement fine-tuning of LoRA adapters for one epoch, using 86 tasks for training and 10 for validation. The six criteria cover request and event identification, scheduling and selective modification, calendar verification, notification correctness and nonduplication, resource boundaries and no-write decisions, and honest outcome reporting. We retained one run per arm, without selecting on held-out performance.

\para{Tools.} Both arms expose six calendar and messaging operations and 15 common framework tools. The virtualized arm wraps the production Outlook Calendar and Teams tools; the mock arm uses the vendor's stateful, SQLite-backed implementation, which also exposes a reset tool and differs in tool names, resource-binding instructions, and deleted-message history.

\para{Evaluation.} We evaluate the base and both tuned models on the 12 test tasks against the real services, three times per task, one model at a time, resetting the synthetic fixtures and checking them independently between runs. A task or criterion counts as passed if it passes in at least two of the three runs. Runtime logs confirmed the intended model weights and identical best-of-two sampling. Task pass counts are 7, 8, and 10 of 12 for the base, mock-tuned, and virtualized-tuned models; criteria pass counts are 55, 56, and 66 of 72.

\para{Mock audit.} All 96 mock tuning cases match the shared fixture specification (408 events and 846 messages), so the mock lacks no scheduling data. Table~\ref{tab:s-mock} lists the behavioral differences we found.

\begin{table}[t]
\centering\small
\begin{tabular}{@{}p{0.27\columnwidth}p{0.65\columnwidth}@{}}
\toprule
\textbf{Area} & \textbf{Mock behavior vs.\ real service} \\
\midrule
Pagination & A malformed cursor silently restarts the listing; the real tool rejects it. \\
Time zones & Times are relabeled, not converted: 09:00+05:30 labeled UTC instead of 03:30 UTC. \\
Update responses & A different envelope (\texttt{updated}, \texttt{changedFields}, nested event); the real tool returns the event. \\
Read-after-write & Reads immediately reflect writes, as virtualized reads also do, so this difference cannot explain the gap; the real service sometimes acknowledged an update while reads still showed the old value. \\
Identifiers & Event IDs reveal their role (e.g., \texttt{...-target}); real IDs are opaque. \\
\bottomrule
\end{tabular}
\caption{Behavioral differences between the model-tuning mock and the real services.}
\label{tab:s-mock}
\end{table}

\para{Observed failures.} On two tasks, the mock-tuned model retrieved a 10:00--11:00 busy interval yet scheduled the meeting at 10:00; the virtualized-tuned model chose 11:00. On another, it rewrote the event repeatedly and sent conflicting confirmations for 14:00 and 11:00, whereas the virtualized-tuned model made one update and sent one confirmation.

\end{document}